\documentclass{article}
\usepackage{graphicx} % Required for inserting images
\usepackage[T1]{fontenc} 
\usepackage{subcaption}
\usepackage{float}
\usepackage{multirow}
\usepackage{comment}
\usepackage{siunitx}
\usepackage{rotating} % doit être chargé avant tablefootnote
\usepackage{tablefootnote}
\usepackage{gensymb}
\usepackage[dvipsnames]{xcolor}
\usepackage[table]{xcolor}
\usepackage{amsmath}
\usepackage{amsfonts}  
\usepackage{bm}
\usepackage{tikz}      
\usepackage[ruled,vlined]{algorithm2e}
\usepackage{hyperref}
\usepackage{geometry}
\usepackage{caption}
\usepackage{booktabs}
\usepackage{arydshln} % Pour utiliser \hdashline dans les tableaux
\usepackage{dblfloatfix} % Pour la gestion des flottants en 2 colonnes
\usepackage{hhline} % Pour dessiner 2 lignes horizontales dans les tableaux

\usepackage{eurosym}

\usepackage[
    authordate,
    backend=biber
]{biblatex-chicago}

\title{Quantifying the Violin Channel of Minima\\to Assess Potential Length Reduction}

\author{
    Philémon Beghin\textsuperscript{1,2} \and
    Anne-Emmanuelle Ceulemans\textsuperscript{1,3,4} \and
    François Glineur\textsuperscript{1,2}
}

\date{\small
    \textsuperscript{1}UCLouvain, UCLouvain, Louvain-la-Neuve, Belgium \\
    \textsuperscript{2}Institute of Information and Communication Technologies, Electronics and Applied
Mathematics (ICTEAM), Louvain-la-Neuve, Belgium \\
\textsuperscript{3}Institute for the Study of Civilisations, Arts and Letters (INCAL),
Louvain-la-Neuve, Belgium\\
\textsuperscript{4}Musical Instruments Museum (MIM), Brussels, Belgium
}

\begin{document}

\maketitle

%\vspace{0.3cm}
%\begin{center}
%{\large\bfseries Abstract}
%\end{center}

\begin{abstract}
\noindent Historical instruments of the violin family have undergone various morphological modifications since the Baroque period. The most common are reductions in width and length, carried out to conform to dimensional standards that emerged during the 18th century. Identifying such alterations is of major interest for organology, yet length reduction in particular remains difficult to detect: the modifications are subtle, instruments have aged and deformed over centuries, and no quantitative geometric method has so far been proposed for this purpose. This paper introduces a data-driven approach for the geometric characterisation of length reduction, based on the \textit{channel of minima} (the shallow groove running along the contour of violin plates). A regularised smoothing spline is fitted to the raw channel points extracted from photogrammetric 3D models, and the distance between the fitted curve and the plate contour is computed as a function of arc length along the channel. The resulting distance profiles reveal a characteristic convergence of the channel towards the plate contour near the extremities of reduced instruments, consistent with the geometric consequence of material removal. Several scalar features are derived from these profiles and their distributions are examined across a corpus of 25 violins and violas from the Musical Instruments Museum (MIM, Brussels). While the profiles provide a visually compelling geometric signature of length reduction, the overlap between reduced and non-reduced instruments prevents clear automatic discrimination.\\

\noindent \textbf{Keywords:} Violin family; Channel of minima; Length reduction; Photogrammetry; Distance profiles.
\end{abstract}

\section{Historical context and motivation}

The violin family emerged in northern Italy during the 16th century, but the dimensions of its instruments remained highly variable until their progressive standardisation during the 18th century. As a consequence, some historical instruments whose dimensions no longer conformed to later standards were subsequently reduced in size \parencite{ceulemans2023baroque}. \\

\noindent Such alterations can involve reductions in width, length, or both. While width reduction can be investigated through plate elevation features and contour lines \parencite{beghin2025identification,beghin2026elevation}, length reduction requires different geometric indicators. Identifying length reduction from visual inspection alone is particularly challenging: the alterations are often subtle, the instruments have aged and deformed over centuries, and the evidence is further complicated by the fact that reductions are not always uniform \parencite{ceulemans2023baroque,beghin2024discussion}. They may be asymmetric, affect only one extremity, or combine length and width modifications to varying degrees. A quantitative geometric approach is therefore desirable to complement and support the visual assessment traditionally performed by organological experts.\\

\begin{figure*}[htbp]
    \centering
    % Ajuste éventuellement l'espace vertical entre les lignes
    \setlength{\tabcolsep}{3pt}
    \renewcommand{\arraystretch}{1.0}

    % =======================
    % Ligne 1 : 2 paysages
    % =======================
    \begin{subfigure}[t]{0.49\textwidth}
        \centering
        \includegraphics[width=0.9\linewidth]{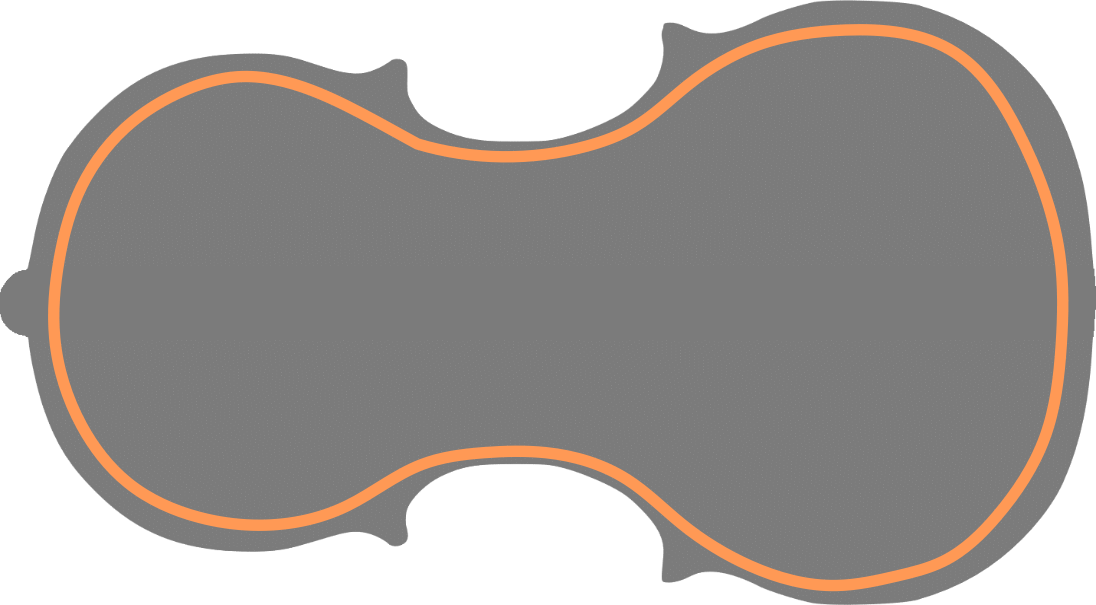}
        \caption{}
        \label{fig:comp-a}
    \end{subfigure}\hfill
    \begin{subfigure}[t]{0.49\textwidth}
        \centering
        \includegraphics[width=0.9\linewidth]{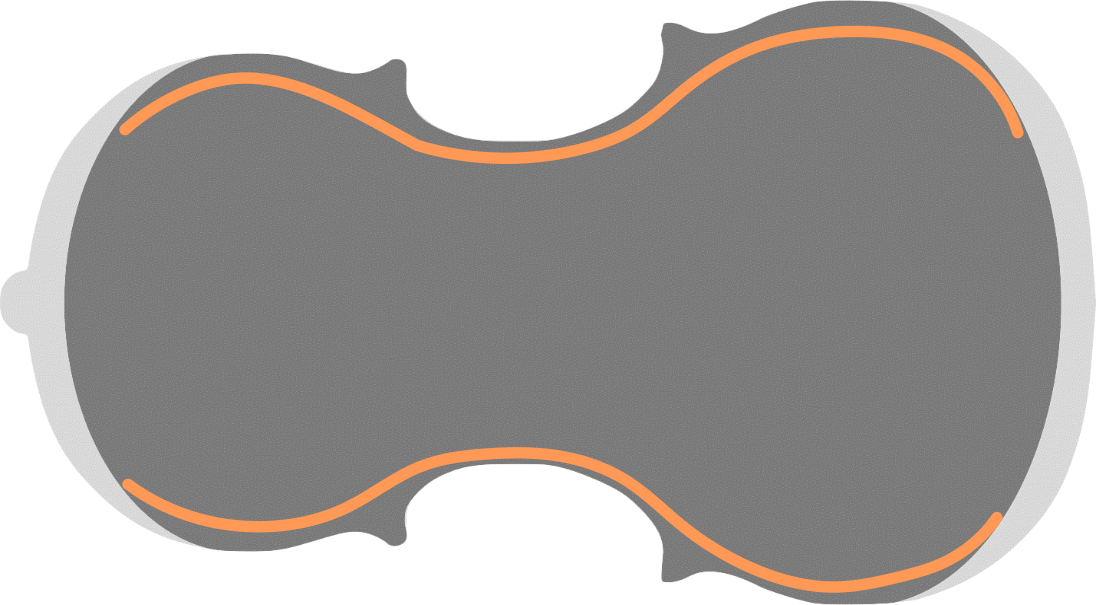}
        \caption{}
        \label{fig:comp-b}
    \end{subfigure}

    \caption{
Theoretical configurations and comparison of channel of minima. (a) Non-reduced instrument. (b) Reduced instrument.}
\label{fig:theoretical_channel}
\end{figure*}

\noindent In the present work, we focus on the \textit{channel of minima,} the shallow groove running around the contour of the violin sound board and back, between the raised central region of the plate and its outer edge. Its theoretical configuration on a non reduced instrument is illustrated in Figure~\ref{fig:comp-a}. When an instrument is reduced in length, a crescent of wood is removed from the extremities of the plates, potentially causing the channel to approach or merge with the newly defined contour (Figure~\ref{fig:comp-b}). \\

\noindent The methodology is validated on 25 instruments from the collection of the Musical Instruments Museum (MIM, Brussels), some of which were suspected of length reduction. An attempt to assess the length reduction status of each instrument in the corpus is provided in Appendix~\ref{appendix:length_reduction_status}. Each instrument will hereafter be referred to by its inventory number (almost always a four-digit number).\\

\noindent Previous work has introduced methods for automatically detecting and characterising width reduction \parencite{beghin2025identification,beghin2026elevation}, whereas the quantitative identification of length reduction remains largely unexplored. Our methodology will consist in approximating the raw channel by a smooth spline, whose distance to the plate contour will then be analysed to identify local signatures of alteration.\\

\noindent The paper is organised as follows. Section~\ref{sec:modelling_channel_minima} describes the geometric modelling of the channel of minima from raw data points to a \textit{smooth} continuous curve. We introduce the \textit{channel-to-contour distance profiles} and quantitative features extracted from these profiles in Section~\ref{sec:channel_to_contour_distance_profiles}. Section~\ref{sec:channel_conclusion} concludes with a short discussion and perspectives.

\section{Geometric modelling of the channel of minima}
\label{sec:modelling_channel_minima}

Our approach relies on photogrammetric 3D models of violin sound boards and backs with submillimetre accuracy \parencite{beghin2023validation}. The plates are delineated and consistently oriented with their plane of symmetry following the procedures described in \parencite{beghin2023validation,beghin2024discussion}, after which the raw points describing the channel of minima are identified from the plate geometry using the method introduced in \parencite{beghin2024discussion}. \\

\noindent The extracted channel points are approximated by a \textit{smoothing spline}: a continuous curve that fits a set of data points by balancing fidelity to the data and regularity of the curve, rather than passing exactly through every point as an interpolating spline would. This approach is particularly suited here, as the raw channel points are noisy and a smooth representation capturing the overall trajectory is preferred over one that follows every local irregularity.\\

\begin{figure}[htbp]
    \centering
    \includegraphics[width=0.65\linewidth]{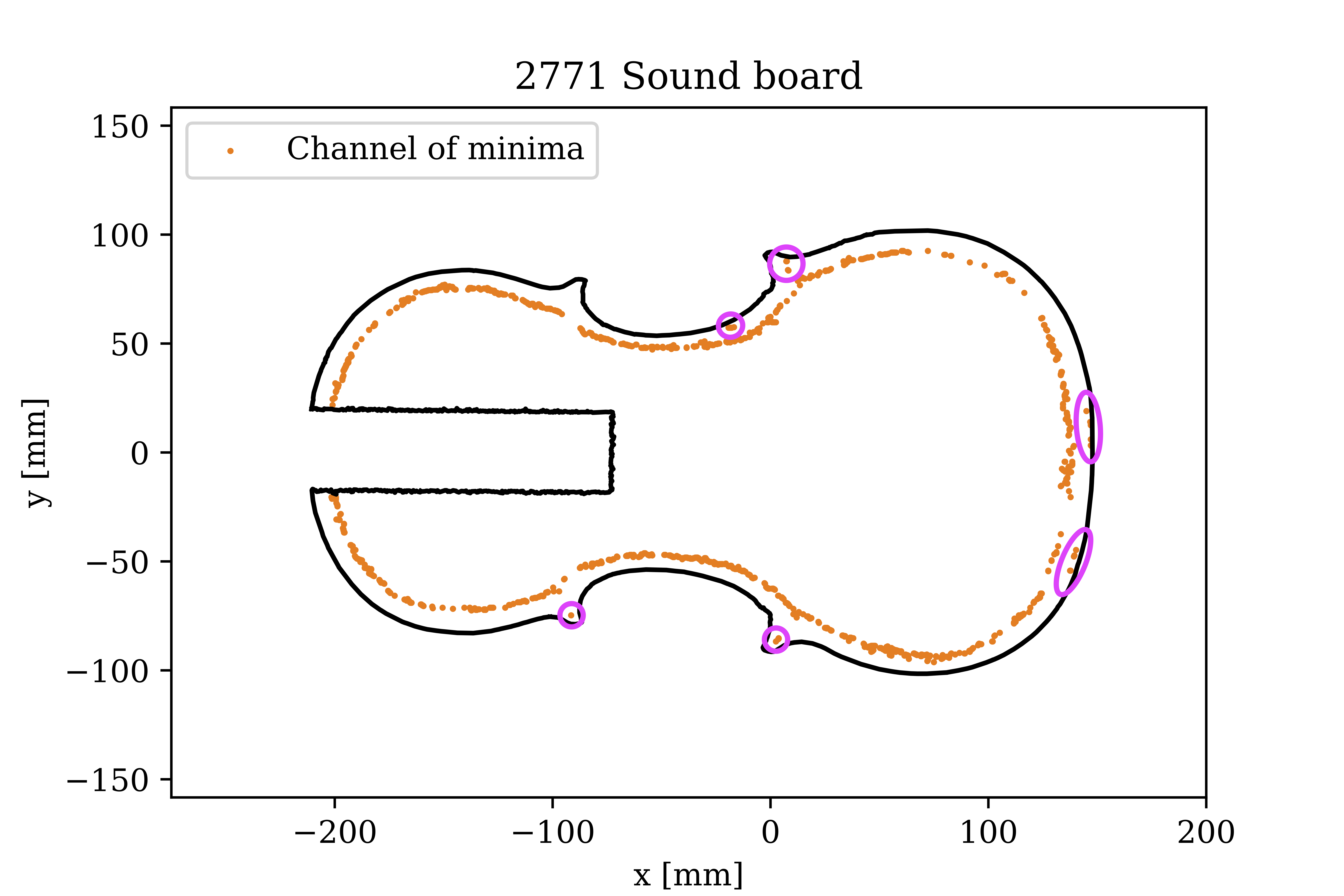}
    \caption{Visual identification of outliers (isolated points or \textit{doubled} segments), highlighted in pink. The raw channel detection procedure comes from \parencite{beghin2024discussion}.}
    \label{fig:outliers_channel}
\end{figure}

\noindent After the raw channel detection \parencite{beghin2024discussion}, some obviously erroneous \textit{points} or \textit{segments} might remain. These are identified by visual inspection, as highlighted in pink in Figure~\ref{fig:outliers_channel}, and manually removed. The single erroneous points are readily traceable. For the segments, we follow a simple criterion to avoid arbitrary removal: if a given segment has no natural continuation outside the region of interest, while an adjacent curve does exhibit such a continuation, that isolated segment is discarded.\\

\noindent After the outliers are removed, an initial smoothing spline is defined using 35 \textit{control points} distributed along a curve derived from the plate contour. We rescale and shift that curve towards its centroid to provide an initial approximation of the expected channel outline. Using a limited number of control points is particularly important in this context. Preliminary experiments in which the spline was fitted more directly to the complete set of raw channel points showed that it was sensitive to point density, point ordering, local clusters, and outliers. The resulting fits consequently required specific adjustments of the smoothing parameters, making such an approach unsuitable for the automatic processing of a larger corpus. By contrast, a reduced number of control points captures the global tendency of the channel while limiting the influence of local irregularities. \\

\noindent The spline parameters are determined through an optimisation procedure combining three complementary objectives. A data-fidelity term, $\mathcal{L}_{\mathrm{data}}$, penalises deviations between the fitted curve and the raw points of the channel of minima. A regularisation term, $\mathcal{L}_{\mathrm{reg}}$, constrains the curvature of the spline in order to favour a smooth and geometrically regular solution. Finally, an anchor term, $\mathcal{L}_{\mathrm{anchor}}$, enforces boundary conditions by constraining the endpoints of the fitted curve to coincide with the first and last measured channel points. The resulting objective function can therefore be expressed as

\begin{equation}
    \mathcal{L}
    =
    \alpha \mathcal{L}_{\mathrm{data}}
    +
    \beta \mathcal{L}_{\mathrm{reg}}
    +
    \alpha \mathcal{L}_{\mathrm{anchor}},
\end{equation}

\noindent where $\alpha$ and $\beta$ control the balance between fidelity to the measured channel points and regularity of the fitted curve. The anchor term shares the weight $\alpha$ with the data-fidelity term, as both express geometric proximity to the measured data. This term is active only for open contours, where the absence of a closure constraint would otherwise leave the curve endpoints free to drift away from the measured data. This is typically the case of sound boards, from which the neck and fingerboard have been physically removed during mesh processing, leaving the upper region of the plate boundary open, as in Figure \ref{fig:outliers_channel}.\\

\begin{figure}[htbp]
    \centering
    \includegraphics[width=0.75\linewidth]{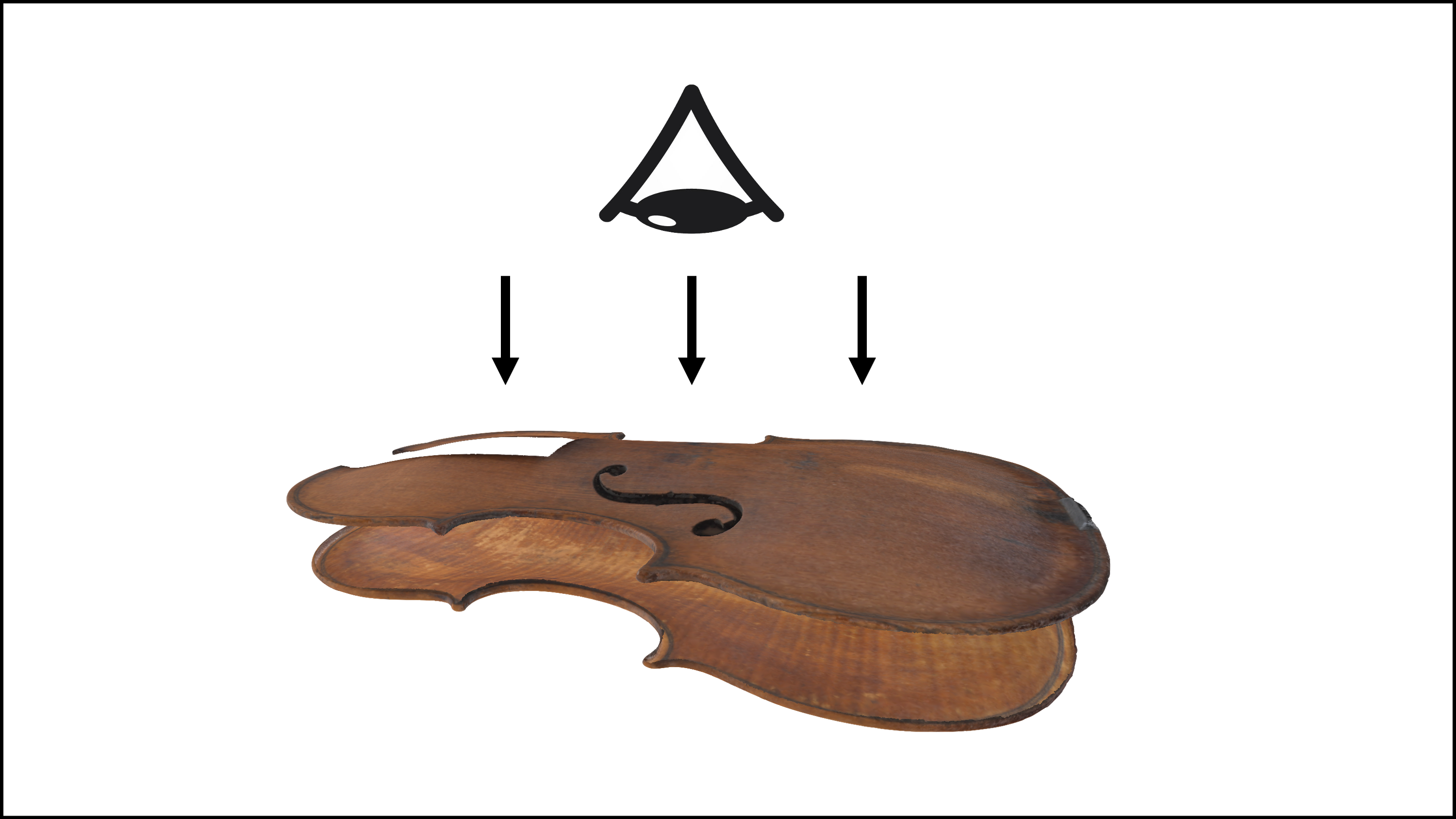}
    \caption{Convention adopted for the plots of this paper. Sound boards are considered as \textit{hills} and backs as \textit{valleys}.}
    \label{fig:convention_plots}
\end{figure}

\noindent Throughout this paper, all geometric plots display the plates viewed from \textit{above}. Sound boards hence appear as \textit{hills} and backs as \textit{valleys}, as illustrated in Figure~\ref{fig:convention_plots}. As a consequence, the geometric characteristics of the backs are viewed \textit{from the inside} of the sound box.\\

\begin{figure}[htbp]
    \centering
    \setlength{\tabcolsep}{3pt}

    \begin{subfigure}[t]{0.49\textwidth}
        \centering
        \includegraphics[width=\linewidth]{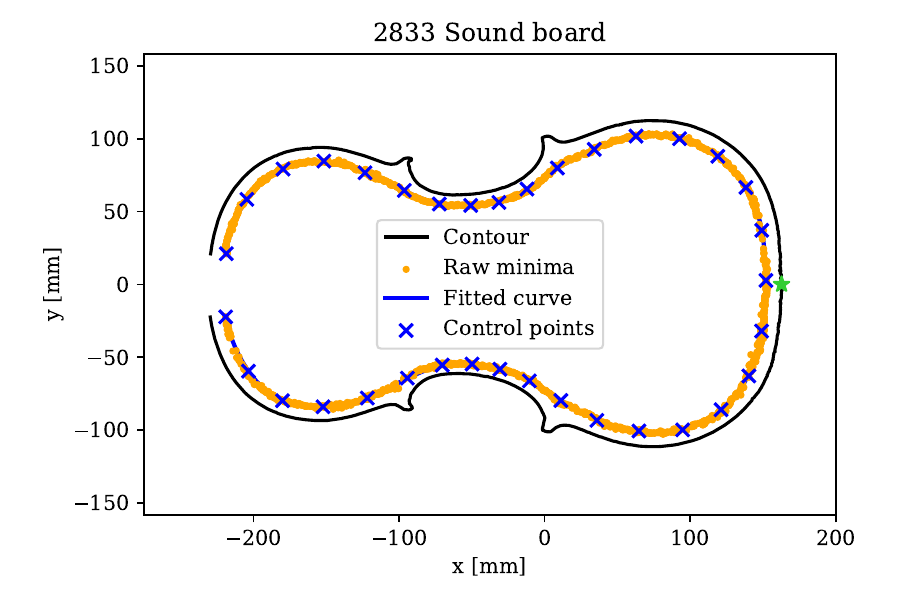}
        \caption{}
        \label{fig:channel_fits_2833-b}
    \end{subfigure}\hfill
    \begin{subfigure}[t]{0.49\textwidth}
        \centering
        \includegraphics[width=\linewidth]{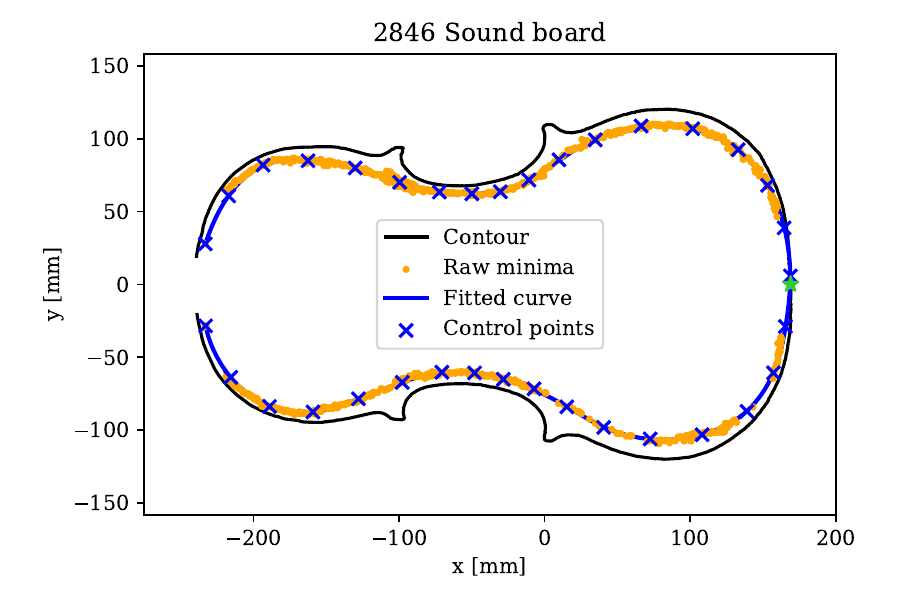}
        \caption{}
        \label{fig:channel_fits_2846-b}
    \end{subfigure}

    \vspace{4pt}

    \begin{subfigure}[t]{0.49\textwidth}
        \centering
        \includegraphics[width=\linewidth]{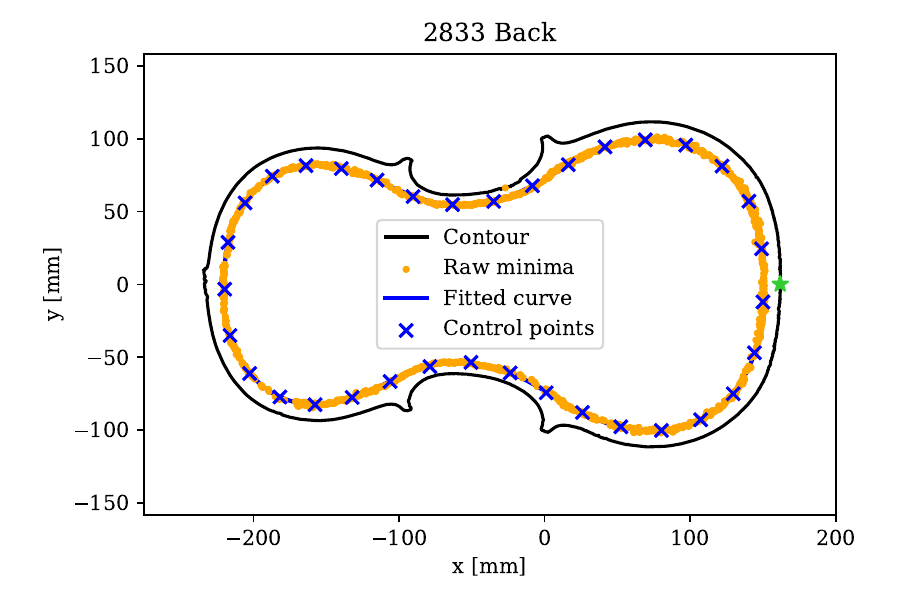}
        \caption{}
        \label{fig:channel_fits_2833-c}
    \end{subfigure}\hfill
    \begin{subfigure}[t]{0.49\textwidth}
        \centering
        \includegraphics[width=\linewidth]{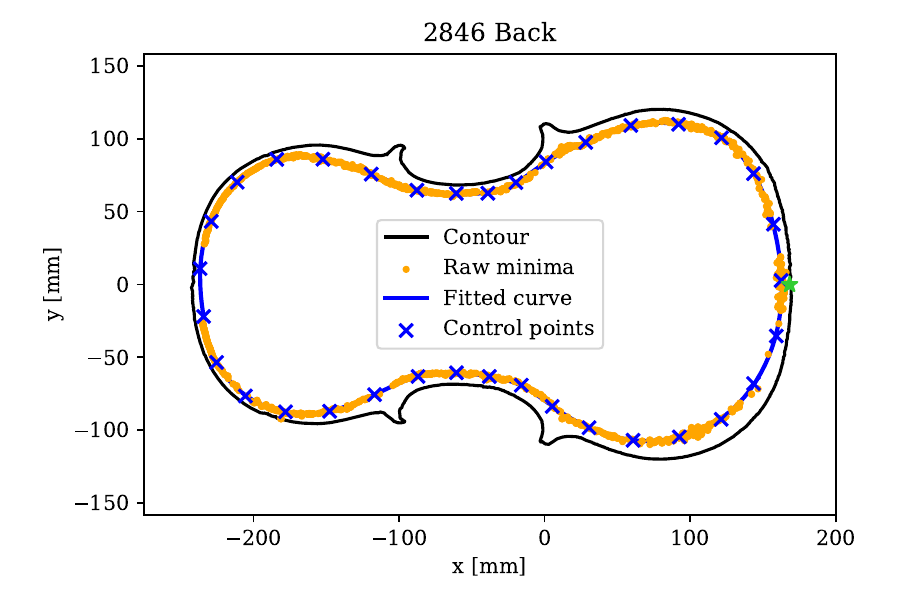}
        \caption{}
        \label{fig:channel_fits_2846-c}
    \end{subfigure}

    \caption{Comparison of channel fitting between viola 2833 (non-reduced, left column) 
    and viola 2846 (reduced, right column).  
    (a--b) Sound board raw minima (orange dots) and spline fitting (blue line). 
    (c--d) Back raw minima (orange dots) and spline fitting (blue line).}
    \label{fig:channel_fits}
\end{figure}

\noindent Examples of the resulting fits are shown in Figure~\ref{fig:channel_fits} for two instruments of the corpus: violas 2833 and 2846. The raw points of the channel (identified using the procedure described in \parencite{beghin2024discussion}) are shown in orange, while the fitted spline is shown in blue and the instrument contour in black. The control points used to define the spline are indicated by crosses. Finally, the point where the longitudinal symmetry axis of the instrument intersects the plate contour on its lower side is marked by a green star (more about this in Section \ref{sec:channel_to_contour_distance_profiles}). For clarity on the sound board plots, the rectangular region left by the removal of the fingerboard is not shown. These examples show that the raw minima and the spline outline are consistent with the theoretical configurations in Figure \ref{fig:theoretical_channel}. 

\section{Channel-to-Contour Distance Profiles}
\label{sec:channel_to_contour_distance_profiles}

\noindent Once a smooth representation of the channel has been obtained, its position relative to the plate outline can be quantified. The fitted spline is sampled at 500 points, and for each sample the Euclidean distance to the nearest point on the plate contour is computed. The measurements are represented as a function of arc length\footnote{The arc length of the channel is equal to the length the channel would measure if it were a string straightened out.} along the fitted spline. This representation preserves the spatial evolution of the \textit{channel-to-contour distance} and thereby allows the identification of local regions in which the channel approaches or departs from the plate edge. Such local variations are particularly relevant to the detection of length reduction. \\

\begin{figure}[htbp]
    \centering

    \begin{subfigure}[t]{0.49\textwidth}
        \centering
        \includegraphics[width=\linewidth]{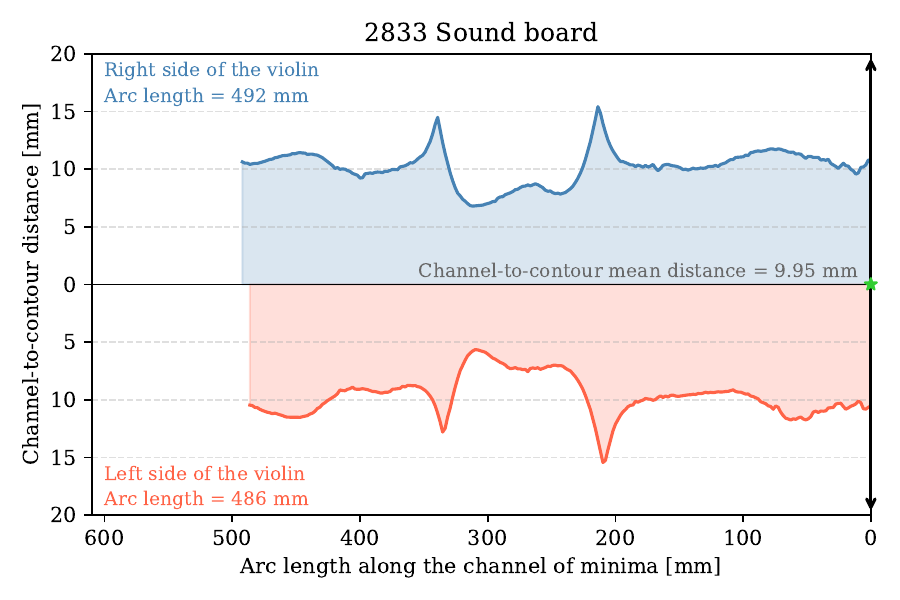}
        \caption{}
        \label{fig:channel_contour_distance-a}
    \end{subfigure}\hfill
    \begin{subfigure}[t]{0.49\textwidth}
        \centering
        \includegraphics[width=\linewidth]{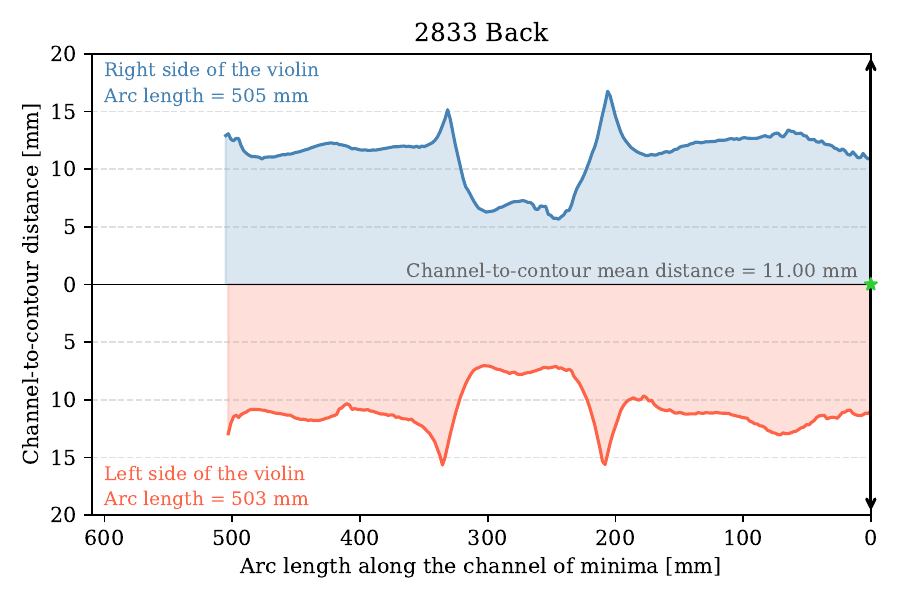}
        \caption{}
        \label{fig:channel_contour_distance-c}
    \end{subfigure}

    \vspace{4pt}

    \begin{subfigure}[t]{0.49\textwidth}
        \centering
        \includegraphics[width=\linewidth]{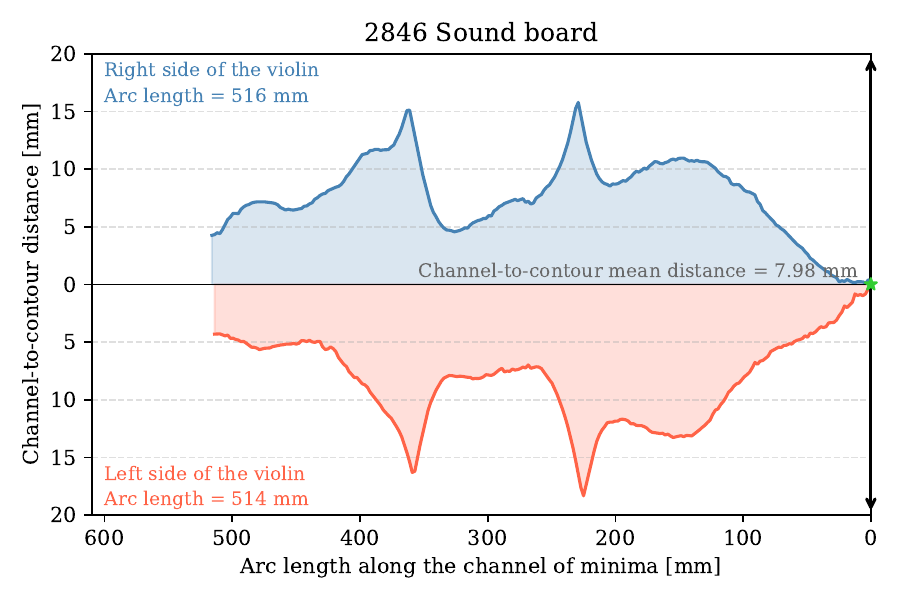}
        \caption{}
        \label{fig:channel_contour_distance-b}
    \end{subfigure}\hfill
    \begin{subfigure}[t]{0.49\textwidth}
        \centering
        \includegraphics[width=\linewidth]{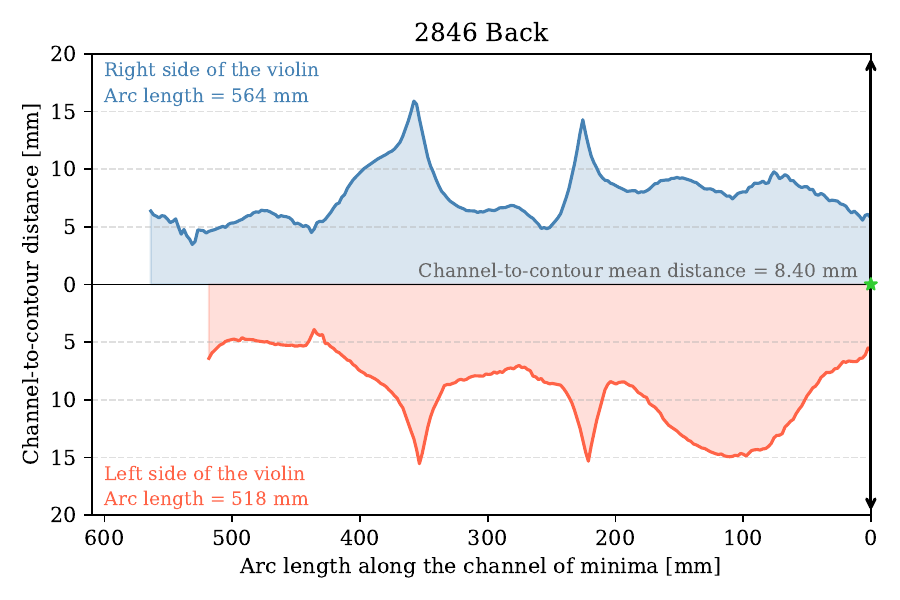}
        \caption{}
        \label{fig:channel_contour_distance-d}
    \end{subfigure}

    \caption{Channel-to-contour distance as a function of arc length along the channel of minima. Upper curves (blue) correspond to the right side; lower curves (red) to the left side. The green star indicates the point where the longitudinal axis of symmetry intersects the plate contour on its lower side. (a--b) Viola 2833 (non-reduced): sound board and back. (c--d) Viola 2846 (reduced): sound board and back.}
    \label{fig:channel_contour_distance}
\end{figure}

\noindent Figure~\ref{fig:channel_contour_distance} illustrates these distance profiles for instruments 2833 and 2846. Identical axis ranges are used to facilitate direct comparison between instruments. The right and left sides of the plates are represented separately, with the longitudinal symmetry axis of the instrument corresponding to the $x$-axis. Vertical coordinates on each distance profile represent the channel-to-contour distance, whose sign serves only to distinguish the two sides of the instrument: positive values (above the axis, in blue) correspond to the right side and negative values (below the axis, in red) to the left side. In both cases, the magnitude of the value represents the actual Euclidean distance between the fitted channel and the plate contour. This mirrored representation simultaneously visualises the evolution of the channel-to-contour distance along both sides and facilitates the identification of local asymmetries between them. The origin of the arc length axis (rightmost point of the distance profile) corresponds to the point where the longitudinal symmetry axis of the instrument intersects the plate contour on its lower side, marked by a green star in Figures~\ref{fig:channel_fits} and \ref{fig:channel_contour_distance}. Reading the distance profile from right to left thus follows the channel trajectory in the same direction as it appears on the spline fitting figures. The characteristic peaks visible in the profiles are associated with the four corners of the violin, where the channel naturally lies further from the contour. \\

\noindent The profile obtained for the non-reduced instrument 2833 exhibits a relatively stable separation between the channel of minima and the plate contour. The mean distance, computed over the 500 sampled points of the fitted spline, is \SI{9.95}{\mm} for the sound board and \SI{11.00}{\mm} for the back. Apart from local variations associated with the four corners, the channel therefore remains clearly separated from the contour throughout the plate. A remarkably different behaviour is observed for the reduced instrument 2846. The channel progressively approaches the plate contour towards the extremity of both traces (left and right side of the instrument), where the distance converges towards zero. This behaviour is consistent with the expected geometric consequence of length reduction illustrated schematically in Figure~\ref{fig:theoretical_channel}: when material is removed from the end of a plate, the newly defined contour can approach, intersect, or partially remove the original channel of minima. It should be noted that instruments 2833 and 2846 do not share the same original dimensions; the lower mean distance of instrument 2846 is therefore not attributable to a smaller plate size. The mean channel-to-contour distance is consequently lower for this instrument, reaching \SI{7.98}{\mm} for the sound board and  \SI{8.40}{\mm} for the back, even though instrument 2846 is longer and wider than instrument 2833. If we normalise the channel-to-contour mean distance by the length of the violin plate, we obtain, for the sound boards, ratios of 2.52\% for the non-reduced instrument and 1.94\% for the reduced one. For the backs, those ratio become respectively 2.78\% and 2.04\%. \\ 

\noindent The mean distance alone, however, is unlikely to provide a sufficient criterion for identifying length reduction. For comparison, viola 2836, another non-reduced viola made by the same maker as instrument 2846, exhibits a mean channel-to-contour distance of \SI{9.30}{\mm} for the sound board (\SI{11.32}{\mm} for the back). While the reduced instrument 2846 therefore presents a lower mean value than the two non-reduced examples considered here, the most informative signature of reduction appears to lie in the local evolution of the distance profile, and particularly in the convergence of the channel towards the contour near the extremities of the plate. \\

\begin{figure}[htbp]
    \centering
    \includegraphics[width=0.65\linewidth]{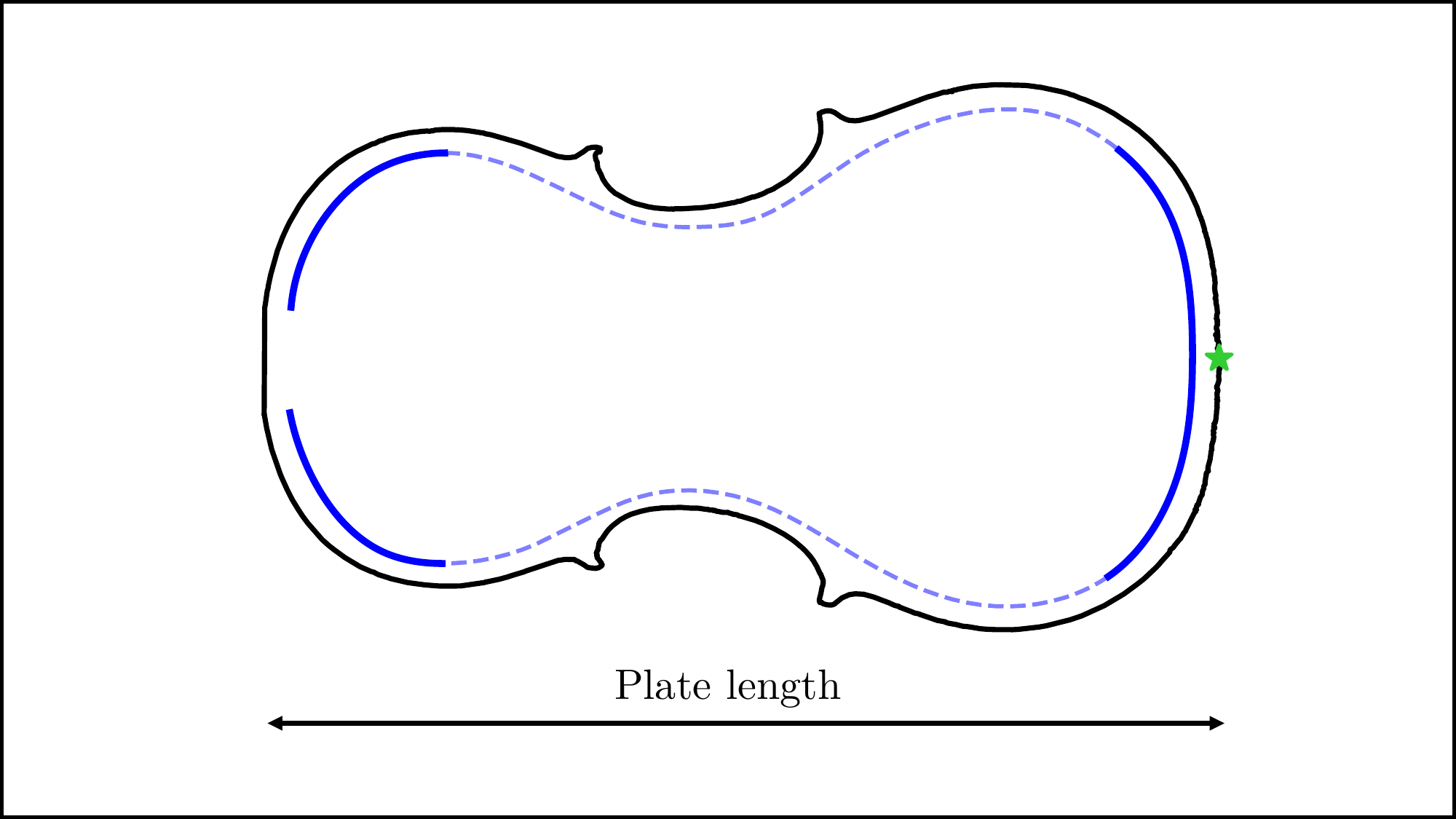}
    \caption{Highlight on the 50 first and 50 last points of each half of the distance (solid line). The green star marks the origin of the arc length axis, common to both left and right sides. The \textit{significative} mean channel-to-contour distance is computed based on those 200 points.}
    \label{fig:channel_lengths_explained}
\end{figure}

\noindent To capture this behaviour more quantitatively, a \textit{significative} mean channel-to-contour distance $\bar{d}_{\mathrm{sign.}}$ is defined by restricting the average to the 50 first and 50 last points of each half of the distance profile (200 points in total). Those points represent the portions of the channel closest to the plate extremities, and are drawn as solid lines in Figure~\ref{fig:channel_lengths_explained}. They are introduced to avoid any bias in the mean due to the contour-to-channel distance which increases significantly close to the four corners. The significative mean distance is expected to be systematically lower for reduced instruments, where the channel converges towards the contour at both ends. The ratio of the significative mean distance to the global mean distance is also computed, and provides a normalised indicator of the degree of convergence: a ratio close to unity indicates a spatially uniform channel-to-contour distance, while a lower ratio reflects a stronger convergence at the extremities. \\

\noindent Based on this significative mean distance and some characteristic dimensions of the instrument, we introduce four dimensionless ratios to further characterise the channel geometry:

\begin{align*}
    r_1 &= \frac{\bar{d}_{\mathrm{sign.}}}{L}, \\
    r_2 &= \frac{s}{L}, \\
    r_3 &= \frac{\bar{d}_{\mathrm{sign.}}}{s}, \\
    r_4 &= \frac{s}{L} \cdot \bar{d}_{\mathrm{sign.}}.
\end{align*}

\begin{sidewaysfigure}[htbp]
    \centering
    \includegraphics[width=0.75\linewidth]{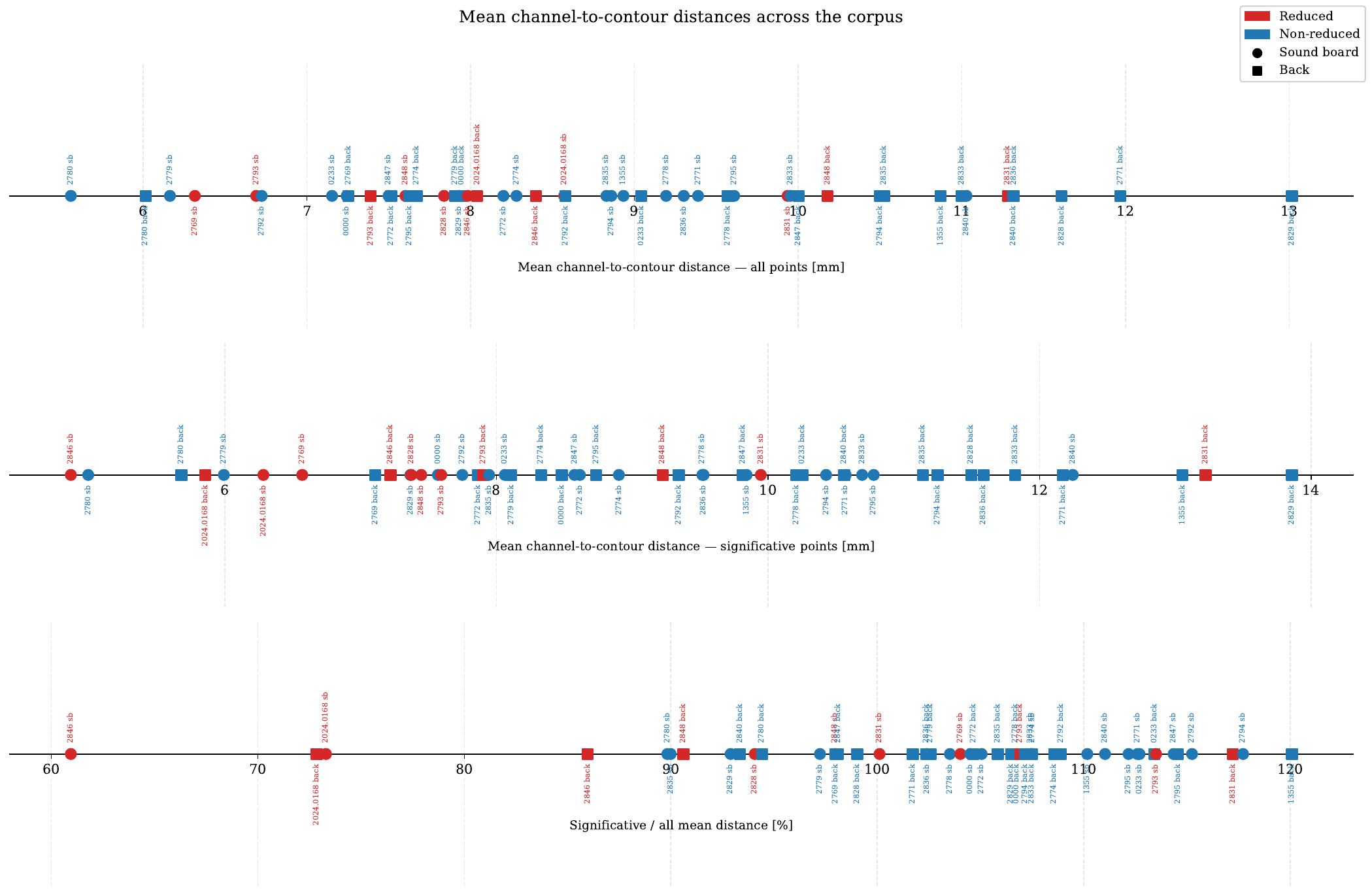}
    \caption{Distribution of the mean channel-to-contour distances across the corpus, sorted in ascending order. Red markers indicate reduced instruments, circles denote sound boards and squares backs. The upper line represents the mean channel-to-contour distance based on 500 points; the middle line represents the significative mean channel-to-contour distance based on 200 points, and the lower line shows the ratio of the significative mean distance by the mean distance.}
    \label{fig:distance_ratios}
\end{sidewaysfigure}

\begin{sidewaysfigure}[htbp]
    \centering
    \includegraphics[width=0.6\linewidth]{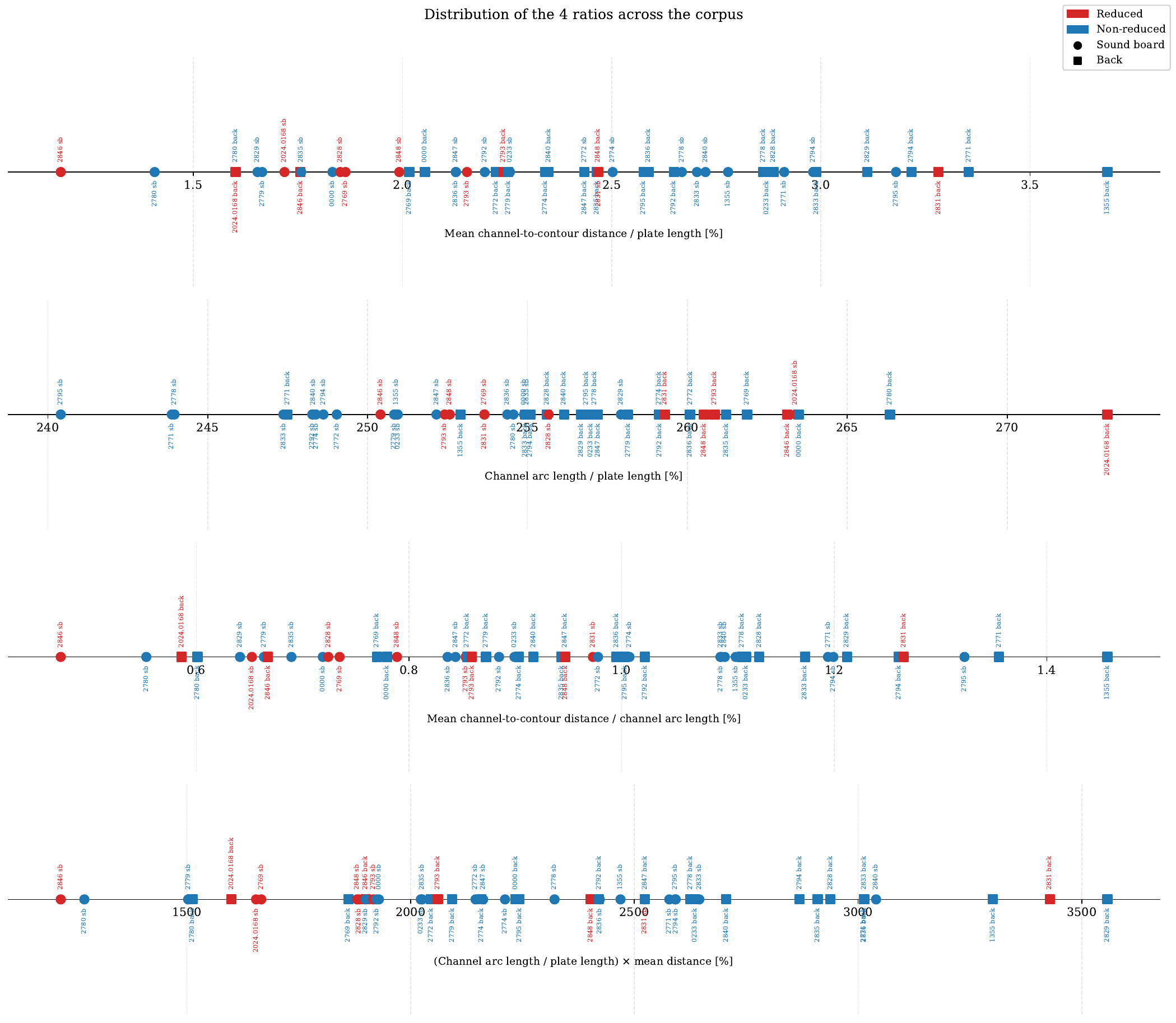}
    \caption{Distribution of the four ratios $r_1$ to $r_4$ across the 50 plates of the corpus, sorted in ascending order. Red markers indicate reduced instruments, circles denote sound boards and squares backs.}
    \label{fig:channel_ratios}
\end{sidewaysfigure}

\noindent The first ratio, $r_1$, is defined as the significative mean channel-to-contour distance $\bar{d}_{\mathrm{sign.}}$ normalised by the plate length $L$. The second ratio, $r_2$, expresses the total arc length of the channel $s$ relative to the plate length $L$. The third ratio, $r_3$, normalises the significative mean distance $\bar{d}_{\mathrm{sign.}}$ by the channel arc length $s$ rather than the plate length. This dissociates the distance information from the overall plate size. Finally, the fourth ratio, $r_4$, is defined as the product of $r_2$ and the significative mean distance. It combines both the spatial extent of the channel and its proximity to the contour into a single scalar. The distributions\footnote{In the distribution plots, the \textit{back bottom} and \textit{back top} regions, further introduced in Appendix \ref{appendix:length_reduction_status}, have been merged into a single \textit{back} entity per instrument. Regarding the reduction label, only instruments assessed as \textit{reduced} or \textit{likely reduced} in Appendix \ref{appendix:length_reduction_status} were considered as \textit{reduced} in Figures~\ref{fig:distance_ratios} and~\ref{fig:channel_ratios} (in opposition to \textit{non-reduced} or \textit{possibly reduced} labels). When \textit{back bottom} and \textit{back top} carried different labels, the \textit{likely reduced} label took precedence over the \textit{non-reduced} or \textit{possibly reduced} label for the merged back entity.} of these quantities across the full corpus of 25 instruments (50 plates in total) are shown in Figures~\ref{fig:distance_ratios} and~\ref{fig:channel_ratios}. \\

% =======================
% Figure page de gauche
% =======================

% =======================
% Figure page de gauche
% =======================

\noindent Visual inspection of the distribution plots does not reveal any clear trend to distinguish reduced from non-reduced instruments across the seven geometric features considered. Sound boards mostly present lower distance values or ratios than backs, as reduced instruments do compared to the non-reduced ones. However, this is not an absolute rule, and the distributions of reduced and non-reduced instruments overlap considerably, preventing any clear distinction between the two classes. As an exploratory test, the six remaining features (excluding the global mean channel-to-contour distance computed over all spline points) were given to two classifiers already used in our previous works~\parencite{beghin2025identification,beghin2026elevation}: a Support Vector Machine (SVM) with a Radial Basis Function (RBF) kernel (regularisation parameter $C=1$), and a decision tree of depth~3 (Gini impurity criterion). We would expect the decision tree to perform well in this context, as the classification task essentially consists in finding specific thresholds on scalar quantities. Each classifier is evaluated using \textit{leave-one-out cross-validation} (LOOCV): one instrument is set aside as the test case while the model is trained on the remaining 24, and this process is repeated for each instrument in turn. Performance is measured by the \textit{balanced accuracy}, which accounts for class imbalance by averaging the accuracy separately on reduced and non-reduced instruments, so that a classifier that always predicts the majority class achieves only 50\%. The results, reported in Table~\ref{tab:svm_tree_channel}, indicate moderate LOOCV performance for both models. The gap between the balanced accuracy on the training data and the LOOCV balanced accuracy is substantial for both models, suggesting overfitting on the small corpus. Ratio $r_4$ was the most informative feature in the context of the decision tree, with an importance of 49.15\% on the training data, while both $r_3$ and the significative mean distance were left unused\footnote{A common heuristic for decision trees suggests setting the maximum depth close to $\lfloor \log_2(n_{\mathrm{samples}}) \rfloor$, which gives a value of 6 for a corpus of 50 instruments. The results obtained with this deeper tree are however nearly identical: a training balanced accuracy of 92\% and a LOOCV balanced accuracy of 66\%, with $r_4$ remaining the most informative feature (48.64\%) and both $r_3$ and the significative mean distance left unused. The negligible change in performance suggests that either the tree is already overfitting at a maximum depth of 3, or more likely, that the corpus is simply too small to support a more complex model.}. In line with the fundamental limitations of machine learning on small and imbalanced corpora~\parencite{beghin2025identification,beghin2026elevation,fochon2026exploratory}, and given the difficulty of identifying discriminative features from the channel geometry alone, we do not pursue this direction further.\\

\begin{table}[h]
\centering
\begin{tabular}{lcc}
\hline
 & \textbf{SVM} & \textbf{Decision tree} \\
 & \textbf{(RBF, $C = 1$)} & \textbf{(Gini, max.\ depth $= 3$)} \\
\hline
Training balanced accuracy [\%] & 80 & 88 \\
LOO balanced accuracy [\%]      & 62 & 60 \\
\hline
\end{tabular}
\caption{Classification results for the two models trained on the five geometric features. Balanced accuracy is reported to account for class imbalance between reduced and non-reduced instruments.}
\label{tab:svm_tree_channel}
\end{table}

\section{Conclusion}
\label{sec:channel_conclusion}

\noindent The analysis presented in this paper demonstrates that the channel of minima carries geometric information relevant to the detection of length reduction. The distance profiles of instrument 2846 in Figure~\ref{fig:channel_contour_distance} clearly illustrate the expected convergence of the channel towards the plate contour for a reduced instrument. This is not the case for a non-reduced instrument. This local convergence is the most visually compelling signature identified in this paper. It motivates the construction of the significative mean distance, which focuses on the most relevant parts of the distance profile, and its associated ratios. However, the reduction of these profiles to a small set of scalar features discards a large part of the information. The ratios $r_1$ to $r_4$ summarise the channel-to-contour distance behaviour into a single number. When displaying the full distribution of ratios, we see that they overlap between reduced and non-reduced instruments, as observed in Figures~\ref{fig:distance_ratios} and~\ref{fig:channel_ratios}, making a clear distinction between classes impossible. Automatic classifiers were also unable to exploit the data, consistent with the limitations highlighted in \parencite{beghin2025identification,beghin2026elevation,fochon2026exploratory}. A perspective would be to examine the distance profiles more closely in order to analyse, for instance, the local minima, the local slope at the plate extremities, the asymmetry between the sound board and the back profiles, or the asymmetries between the left and right sides of the same plate profile. \\

\noindent An additional observation concerns the channel itself after reduction. The treatise of Tolbecque~\parencite{tolbecque1903art} recommends that luthiers reconstruct the channel of minima once a reduction has been carried out. In practice, however, this is far from straightforward: the removal of wood leaves the plate with insufficient thickness to carve a new channel easily. A skilled luthier may nonetheless manage to do so, for instance by exploiting the \textit{doubling}\footnote{The doubling is a thin wooden patch glued to the inner face of the plate, which allows the luthier to locally adjust its thickness after material has been removed.} or by subtly bending the edge of the plate~\parencite{ceulemans2023baroque}. This remark has direct consequences for the geometric analysis developed in this paper: if the channel was partially or fully reconstructed after reduction, its distance to the contour may no longer reflect the original reduction, potentially masking the very signature we seek to detect. \\

\noindent Finally, a broader perspective would be to combine the geometric features introduced throughout this paper with those developed for width reduction\footnote{It should be noted that instruments reduced in width are generally also reduced in length, though the converse does not necessarily hold.} in~\parencite{beghin2025identification,beghin2026elevation}, and with historical metadata, to build a complete \textit{instrument identity card}. On this basis, we may attempt to establish a clear reduction status of the instruments. 

\printbibliography   

\appendix

\section{Length Reduction Status of Violins and Violas}
\label{appendix:length_reduction_status}

\begin{figure}[htbp]
    \centering
    \begin{subfigure}[t]{0.48\textwidth}
        \centering
        \includegraphics[width=1.15\linewidth]{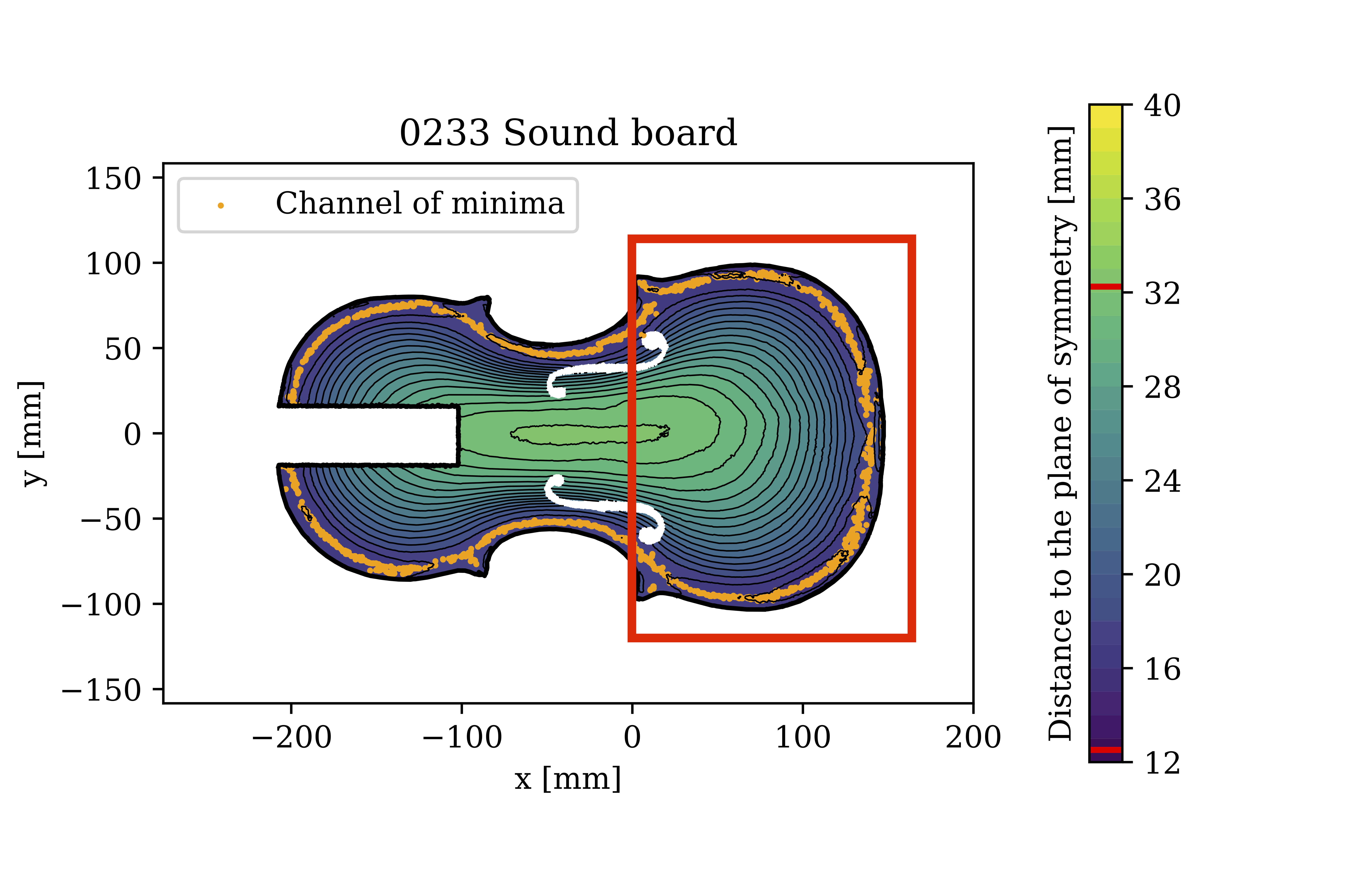}
    \end{subfigure}
    \hfill
    \begin{subfigure}[t]{0.48\textwidth}
        \centering
        \includegraphics[width=1.15\linewidth]{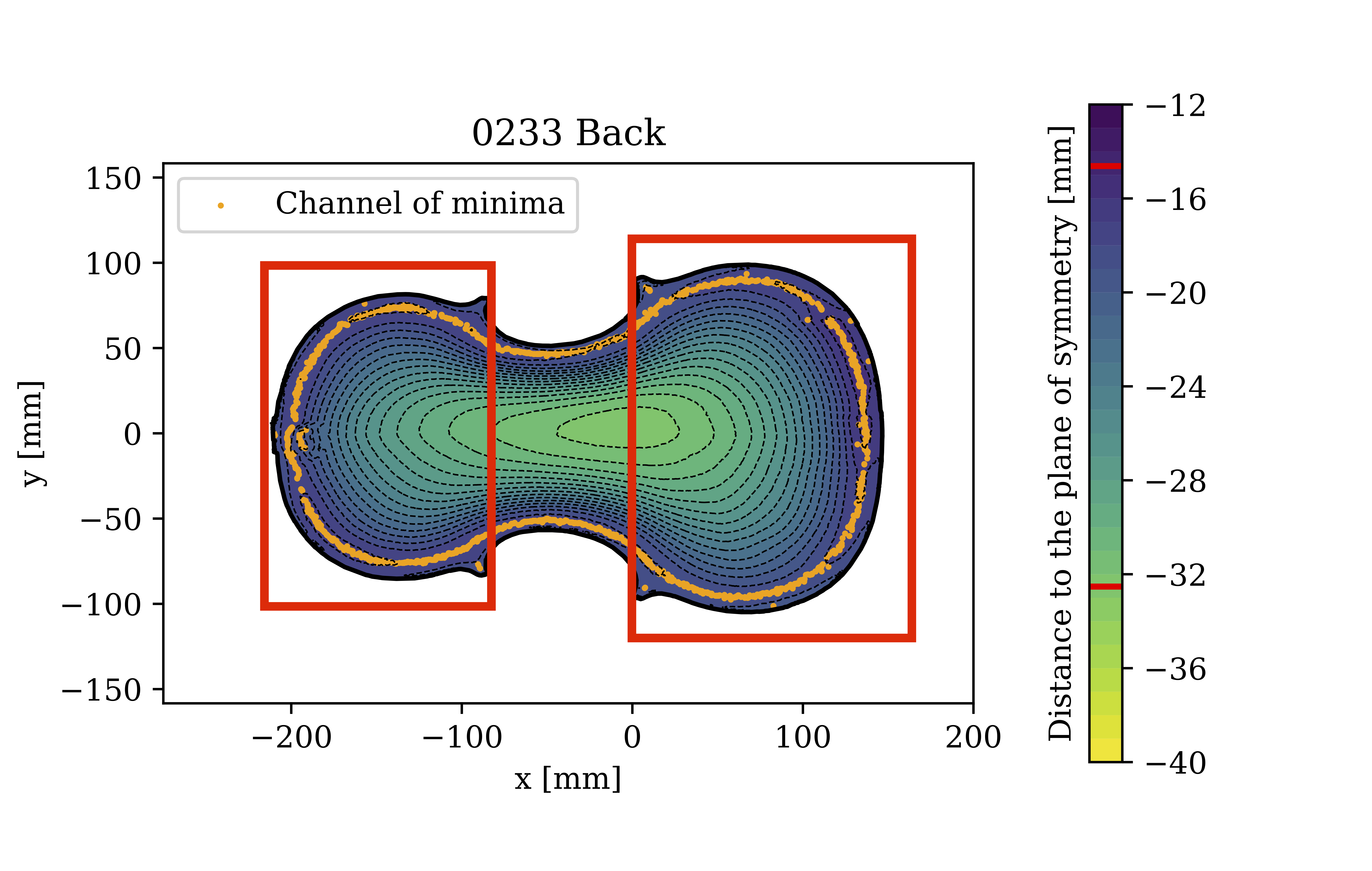}
    \end{subfigure}
    \caption{Focus on the violin sound board, and the top and bottom parts of the back (red frames).}
    \label{fig:sb_bt_bb}
\end{figure}

\noindent Table~\ref{tab:length_reduction_status} compiles the length reduction assessment of the corpus. This assessment was based on the expertise of several luthiers and musicologists (including Pr. Anne-Emmanuelle Ceulemans) who conducted endoscopic examinations, visual analyses of the wood patterns, and tactile assessments. Given the geometric complexity of the instruments, the scarcity of historical documentation, and the unintentional deformations that instruments may have undergone over time (cracks, twists, or depression at the top of their arching), the accuracy of this classification remains uncertain (which is acknowledged by the experts themselves). Nevertheless, it constitutes the most reliable source available to date regarding the reduction status of the instruments. The three columns of the table correspond to the three plate regions highlighted in red in Figure~\ref{fig:sb_bt_bb}: the sound board, the lower back (\textit{back bottom}), and the upper back (\textit{back top}). The distinction between the \textit{back bottom} and \textit{back top} columns arises from the fact that only one crescent of wood may have been removed, instead of the two suggested in Figure~\ref{fig:comp-b}. Finally, a sound board and a back do not always have the same reduction status because one of the two plates may have been changed over time and may not be the original one, while the second one has been preserved \parencite{ceulemans2023baroque}. This further complicates the automatic detection of reduction. \\

\noindent We remind that in the distribution plots in Figures \ref{fig:distance_ratios} and \ref{fig:channel_ratios}, the \textit{back bottom} and \textit{back top} regions have been merged into a single \textit{back} entity per instrument. Regarding the reduction label, only instruments assessed as \textit{reduced} or \textit{likely reduced} in Appendix \ref{appendix:length_reduction_status} were considered as \textit{reduced} in Figures~\ref{fig:distance_ratios} and~\ref{fig:channel_ratios} (in opposition to \textit{non-reduced} or \textit{possibly reduced} labels). When \textit{back bottom} and \textit{back top} carried different labels, the \textit{likely reduced} label took precedence over the \textit{non-reduced} or \textit{possibly reduced} label for the merged back entity.

\begin{table}[htbp]
\centering
\begin{tabular}{lccc}
\toprule
\textbf{Instrument} & \textbf{Sound board} & \textbf{Back (bottom)} & \textbf{Back (top)} \\
\midrule
0233         & no       & no       & no       \\
1355        & no       & no       & no       \\
2769        & likely   & no       & no       \\
2771        & no       & no       & no       \\
2772        & no       & no       & no       \\
2774        & possible & possible & no       \\
2778        & no       & no       & no       \\
2779        & possible & possible & possible \\
2780        & no       & no       & no       \\
2792        & no       & no       & no       \\
2793        & yes      & possible & likely   \\
2794        & no       & no       & no       \\
2795        & no       & no       & no       \\
2828        & yes      & possible & possible \\
2829        & no       & no       & no       \\
2831        & yes      & likely   & likely   \\
2833        & no       & no       & no       \\
2835        & no       & no       & no       \\
2836        & no       & no       & no       \\
2840        & possible & possible & no       \\
2846        & yes      & yes      & yes      \\
2847        & no       & no       & no       \\
2848        & likely   & likely   & possible \\
0000        & no       & no       & no       \\
2024.0168   & yes      & yes      & yes      \\
\bottomrule
\end{tabular}
\caption{Length reduction status of the corpus instruments, for three plate regions.}
\label{tab:length_reduction_status}
\end{table}

\end{document}